\documentclass[10pt,twocolumn]{article}

\usepackage[margin=0.72in]{geometry}
\usepackage[T1]{fontenc}
\usepackage[utf8]{inputenc}
\usepackage{lmodern}
\usepackage{microtype}
\usepackage{amsmath,amssymb}
\usepackage{booktabs}
\usepackage{tabularx}
\usepackage{array}
\usepackage{graphicx}
\usepackage{xcolor}
\usepackage{enumitem}
\usepackage{url}
\usepackage[numbers,sort&compress]{natbib}
\usepackage[colorlinks=true,linkcolor=blue!60!black,citecolor=teal!70!black,urlcolor=blue!70!black]{hyperref}

\setlist[itemize]{leftmargin=1.3em, itemsep=2pt, topsep=3pt}
\setlist[enumerate]{leftmargin=1.5em, itemsep=2pt, topsep=3pt}

\title{\textbf{LongMemOS: Zero-LLM-Write Deterministic Long-Term Memory for Enterprise AI Agents}\\[4pt]
\large A Single-Executable, Verifiable Memory Operating System Evaluated Across Five Public Benchmarks (10,957 Dataset--Item Evaluations)}

\author{
  Yi Wang\\
  Fidwell Technology (Dalian Fidwell Technology Co., Ltd.)\\
  \texttt{eval@longmemos.com}
}

\date{November 28, 2026}

\begin{document}

\maketitle

\begin{abstract}
Long-horizon enterprise AI agents must preserve evolving facts, implicit user preferences, and policy revisions across extended multi-session histories. Many existing agent memory pipelines invoke Large Language Models (LLMs) and dense embedding models during ingestion to extract atomic facts, build graphs, or rewrite summaries. In enterprise settings, write-time model invocation adds per-turn inference charges, couples write availability to model endpoints, and can obscure verbatim provenance when summaries are repeatedly rewritten.

We present \textbf{LongMemOS}, a single-executable Rust deterministic memory operating system built around a \textbf{zero-LLM, zero-learned-embedding write path}. Incoming turns are persisted offline into an encrypted, append-only local store partitioned at 32\,KiB UTF-8 character boundaries, paired with server-assigned monotonic sequence numbers, SHA-256 digest verification interfaces, and an embedded lightweight graph index. Conflict tracking and multi-path retrieval are decoupled from critical-path writes via explicit \texttt{supersedes} version chains and optional off-path asynchronous consolidation.

Using a single frozen engine binary (\texttt{SHA-256: 6fe5dc92...}), we report system-level results across five public benchmarks spanning six evaluation sets and \textbf{10,957 dataset--item evaluations} (reusing the 500 LongMemEval item IDs across S and M): \textbf{95.40\%} on LongMemEval-S (477/500), \textbf{92.40\%} on LongMemEval-M (462/500), \textbf{92.86\%} on LoCoMo Cat 1--4 (1,430/1,540; Cat 5: 65.02\%, 290/446), \textbf{71.22\%} pass rate on BEAM 1M and 10M subsets (641/900; mean rubric score 65.24\%), \textbf{75.92\%} mean score (\textbf{80.36\%} pass rate, \textbf{65.42\%} scoring $\ge 0.9$) on PersonaMem-v2 128k (5,000 open-ended items), and \textbf{75.92\%} micro-average (\textbf{66.96\%} four-capability item-pooled; \textbf{64.75\%} paper subtask-grouped at R@10; \textbf{63.67\%} five-bucket pooled; \textbf{63.64\%} R@5 sensitivity; \textbf{91.00\%} CR-SH; \textbf{10.00\%} CR-MH) on MemoryAgentBench (2,071 items). Historical measurements for frozen engine \texttt{6fe5dc92} report a 167\,ms cold start, $\sim$75\,MB typical resident memory (47.1\,MiB observed floor), and $\sim$195\,MB peak memory on BEAM-10M, with USD\,0 in write-time model charges. Separate v2.1 enterprise release tests measured median cold starts of 40.3\,ms on Linux/WSL2 (5.97\,MB idle \texttt{VmRSS}, receipt units) and 59.3\,ms on Windows NTFS (8.33\,MiB working set). We release the 10,957-record sanitized judgment kit~\cite{wang2026longmemos_audit}, offline verifier, and Unified Agent Memory Protocol (UAMP v0.2.0) specification~\cite{wang2026uamp}, alongside a diagnostic analysis of selected failure slices.\footnote{Public Audit Kit: \url{https://github.com/LongmemOS/longmemos-benchmarks} and \url{https://huggingface.co/datasets/LongmemOS/longmemos-benchmarks}. UAMP v0.2.0 Specification \& SDKs: \url{https://github.com/LongmemOS/uamp-spec/releases/tag/v0.2.0}. Blind 72-hour credential inquiries: \texttt{eval@longmemos.com}.}
\end{abstract}

\section{Introduction}
\label{sec:intro}

As AI agents move from short-lived chat sessions to persistent enterprise workflows across engineering, compliance, industrial operations, and customer support, long-term memory has become a core systems challenge. Extending model context windows alone does not resolve long-horizon memory: long prompts incur substantial inference latency and cost, and models exhibit position-dependent degradation such as ``lost in the middle''~\cite{liu2023lost}. Meanwhile, ad-hoc local note files struggle when multi-month histories accumulate concurrent writers, access boundaries, and multi-round specification overrides.

Several agent memory frameworks---including Mem0~\cite{chhikara2025mem0}, Zep/Graphiti~\cite{rasmussen2025zep}, and agentic topic-document architectures such as Infini Memory~\cite{ji2026infini}---invoke LLMs or dense embedding models during ingestion or retrieval loops to extract facts, maintain temporal graphs, or update topic documents. For regulated or offline enterprise deployments, write-time model dependency introduces four practical tensions:

\begin{enumerate}
    \item \textbf{Write-Time Model Cost and Coupling:} Invoking extraction LLMs or embedding services on every turn adds ongoing inference charges and ties write availability to external or GPU-backed model endpoints.
    \item \textbf{Lossy Iterative Rewriting:} Repeatedly compressing prior turns into mutable summaries can drop negative constraints, exact numerical thresholds, or minority exceptions.
    \item \textbf{Deployment Footprint:} Multi-service stacks combining external vector stores, graph databases, and worker processes increase operational complexity and memory requirements on constrained edge or branch hosts.
    \item \textbf{Auditability and Access Boundaries:} Regulated workflows require local data residency, organizational access scoping, and the ability to verify whether recalled text matches an immutable stored record.
\end{enumerate}

We present \textbf{LongMemOS}, a single-executable Rust memory operating system designed around write-path separation and deterministic local indexing. Our contributions are fourfold:

\begin{itemize}
    \item \textbf{Zero-LLM-Write Architecture:} We separate append-only, deterministic ingestion (zero write-time LLM calls, zero learned embeddings, zero network calls) from multi-path deterministic retrieval, explicit \texttt{supersedes} version chains, and optional off-path asynchronous consolidation (Section~\ref{sec:arch}).
    \item \textbf{Unified Agent Memory Protocol (UAMP v0.2.0) and Enterprise Isolation:} We specify an open Data Plane (\texttt{/v2/memories/*}) with hierarchical Scope URI pre-filtering, atomic idempotency, strong commit visibility, and offline Ed25519 license domain isolation, physically separated from an administrative Control Plane (Section~\ref{sec:arch}).
    \item \textbf{Recomputable Five-Benchmark Evaluation (10,957 Evaluations):} We evaluate a single frozen engine digest across six benchmark sets (Section~\ref{sec:results}), report per-benchmark execution and judging metadata explicitly (Section~\ref{sec:eval}), and publish all 10,957 sanitized judgments for offline recomputation~\cite{wang2026longmemos_audit}.
    \item \textbf{Diagnostic Failure Analysis:} We examine 1,638 unique failure/partial-loss items across six targeted slices and a paired recall-depth replay ($K \in \{20, 50, 100\}$), separating observed dossier/literal-match counts from unmeasured causal hypotheses (Section~\ref{sec:limitations}).
\end{itemize}

\section{System Architecture and Design Principles}
\label{sec:arch}

\begin{figure*}[t]
    \centering
    \includegraphics[width=0.98\textwidth]{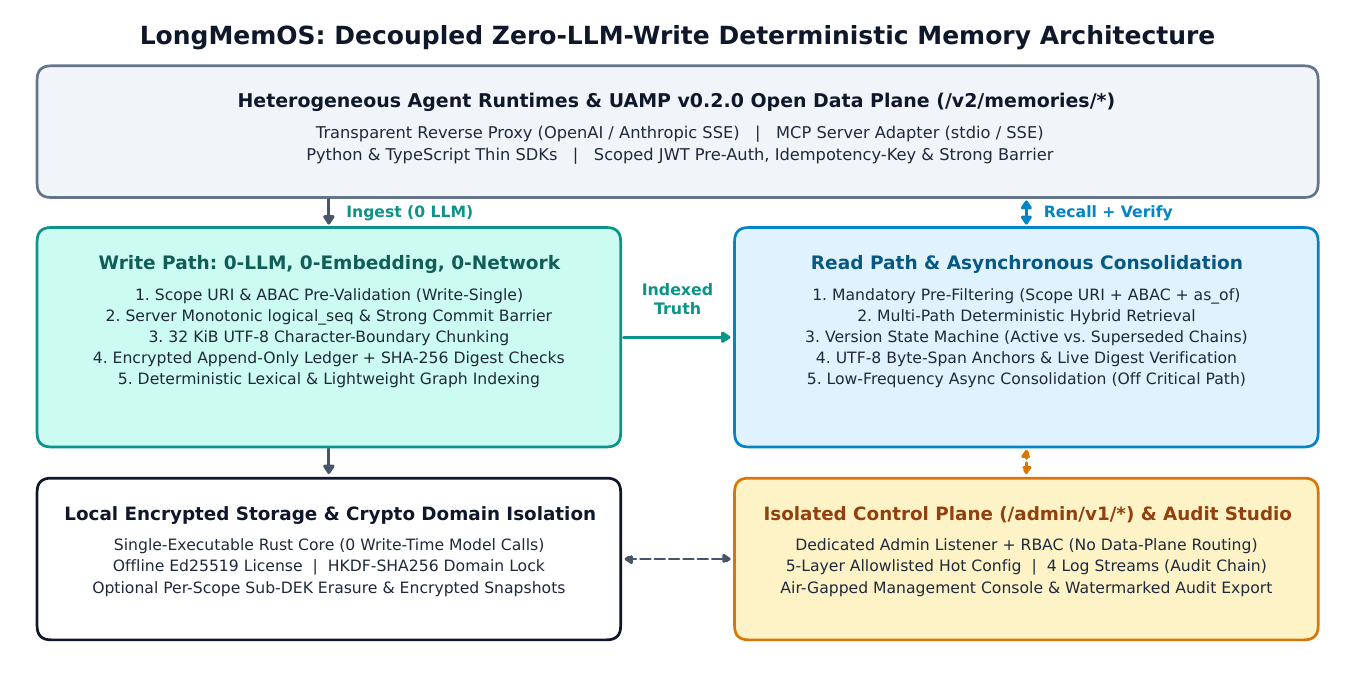}
    \caption{Architecture of LongMemOS. The write path executes deterministic, zero-LLM, zero-embedding local ingestion into an encrypted append-only store with UTF-8 byte-span anchors and SHA-256 digest checks. Multi-path retrieval, version resolution, and isolated control-plane management operate without routing data-plane traffic through the studio.}
    \label{fig:arch}
\end{figure*}

LongMemOS adopts a database-style separation between a lean core engine (\texttt{mb-server}) serving agent runtimes over the open UAMP v0.2.0 Data Plane (\texttt{/v2/memories/*}) and an optional management studio (\texttt{lmos-studio}) communicating exclusively over an isolated Control Plane (\texttt{/admin/v1/*}). Stopping the management console does not interrupt live agent ingestion or recall. Figure~\ref{fig:arch} summarizes the architecture.

\subsection{Zero-LLM-Write Immutable Truth Ledger}
\label{sec:write_path}

Production agent memory cannot rely on an LLM probabilistically deciding when to call a memory tool. On every \texttt{POST /v2/memories/ingest} request, LongMemOS executes zero LLM calls, zero learned embedding computations, and zero outbound network calls.

Incoming UTF-8 payloads are stored verbatim in an encrypted append-only local ledger. Payloads exceeding 32\,KiB are split strictly on UTF-8 character boundaries so multi-byte CJK or Unicode code points are never corrupted. Each committed event receives a server-assigned monotonic logical sequence number and UTC commit timestamp, insulating event ordering from multi-host client clock drift.

To support evidence integrity checks, the UAMP v0.2.0 \texttt{POST /v2/memories/verify} interface accepts an event identifier, optional UTF-8 byte span $[a, b)$, and an independently retained \texttt{expected\_sha256} digest, reading the exact immutable bytes from storage and returning \texttt{recomputed\_sha256} and a boolean match verdict. Any byte-level alteration between commit and verification is detected against the retained digest.

\subsection{Multi-Path Deterministic Retrieval and Version Chains}
\label{sec:read_path}

Rather than destructively overwriting historical entries at write time, LongMemOS retains prior versions and resolves active truth at query and consolidation time:

\begin{itemize}
    \item \textbf{Mandatory Pre-Filtering:} Prior to candidate scoring or graph traversal, queries filter strictly by authorized \texttt{read\_scopes}, ABAC classification ceilings (\texttt{public} $<$ \texttt{internal} $<$ \texttt{confidential} $<$ \texttt{restricted}), and optional Time-Travel snapshot timestamps (\texttt{as\_of}).
    \item \textbf{Multi-Path Deterministic Hybrid Retrieval:} The local query engine combines lexical-morphological matching, deterministic structural anchors from an embedded lightweight graph index, offline cross-lingual concept bridging, and temporal neighborhood signals. An optional semantic plugin interface is retained without altering the zero-dependency default path.
    \item \textbf{Explicit \texttt{supersedes} Chains and Async Consolidation:} Policy or fact revisions are linked via explicit \texttt{supersedes} edges separating \texttt{Active} records from \texttt{Superseded} history while preserving Time-Travel auditability. Cross-session consolidation can optionally run asynchronously during off-peak windows (\textit{Deep-Dream}), off the critical write path.
\end{itemize}

\subsection{UAMP v0.2.0 Data Plane and Enterprise Isolation}
\label{sec:uamp}

LongMemOS exposes the open \textbf{Unified Agent Memory Protocol (UAMP v0.2.0)}~\cite{wang2026uamp} with three practical integration options: (L0) a transparent reverse proxy (\texttt{lmos-proxy}) supporting OpenAI and Anthropic streaming SSE via \texttt{BASE\_URL} redirection; (L1) an MCP server adapter (\texttt{lmos-mcp}, stdio/SSE); and (L2) lightweight Python and TypeScript Thin SDKs.

For multi-agent consistency, UAMP v0.2.0 defines atomic \texttt{Idempotency-Key} handling (replaying cached receipts on duplicate retries and returning \texttt{HTTP 409} on tampered payload conflicts) and strong commit visibility (\texttt{X-LMOS-Consistency: strong}): an acknowledged write is immediately visible to an authorized subsequent recall against the same committed store.

Enterprise access control uses hierarchical \textbf{Scope URIs} (e.g., \texttt{org:acme/branch:tokyo/dept:ops} or \texttt{org:acme/proj:alpha}) with \textit{Write-Single / Read-Merge} rules validated offline via OIDC/JWKS Scoped JWTs. Enterprise builds enforce offline Ed25519 licensing without network activation, binding customer-held root keys ($K_{\text{cust}}$) to a cryptographic license domain identifier ($d$) and domain salt ($\sigma_d$) via HKDF-SHA256:
\begin{equation}
    K_{\text{eff}} = \mathrm{HKDF\text{-}SHA256}(K_{\text{cust}},\, \sigma_d,\, d),
    \label{eq:hkdf}
\end{equation}
and binding $d$ as AEAD associated data on vault headers and encrypted snapshots (\texttt{.lmosbak}). Within the tested vault and \texttt{.lmosbak} paths, a single license supports unlimited offline nodes and cross-node recovery within the same customer domain while rejecting cross-license snapshot restoration or wrong-key vault mounting. Optional per-scope sub-keys support targeted cryptographic erasure (\textit{Crypto-Shredding}) for retired scopes.

\section{Evaluation Methodology and Audit Protocol}
\label{sec:eval}

To ensure reproducible system-level evaluation across five distinct benchmarks, we enforce four audit practices:

\begin{table*}[t]
\centering
\caption{Per-benchmark evaluation configuration. Execution revisions are taken from the archived benchmark matrix. The published run locks record the engine digest, Reader IDs, and configured LLM judge. Item-level judge counts are computed from the published judgments~\cite{wang2026longmemos_audit}. All six sets share the engine SHA-256 prefix \texttt{6fe5dc92}.}
\label{tab:protocol_config}
\small
\begin{tabularx}{\textwidth}{@{}l l l X@{}}
\toprule
\textbf{Benchmark} & \textbf{Exec.\ Commit} & \textbf{Reader Model ID (Run Lock)} & \textbf{Item-Level Judge Distribution} \\
\midrule
LongMemEval (S, M) & \texttt{d186fe63} & \texttt{deepseek-v4-1-flash-261017} & \texttt{gpt-4o-2024-08-06} ($\times$1,000) \\
LoCoMo & \texttt{266a89e5} & \texttt{deepseek-v4.1-flash-1017} & \texttt{gpt-4o-2024-08-06} ($\times$1,986) \\
BEAM (1M, 10M) & \texttt{3019b3df} & \texttt{deepseek-v4.1-flash-1017} & \texttt{gpt-4o-2024-08-06} ($\times$900) \\
PersonaMem-v2 128k & \texttt{f82705d8} & \texttt{deepseek-v4.1-flash-1017} & \texttt{gpt-4o-2024-08-06} ($\times$5,000) \\
MemoryAgentBench & \texttt{df6f14c8} & \texttt{deepseek-v4.1-flash-1017} & \texttt{deterministic} ($\times$1,671); \texttt{gpt-4o-2024-08-06} ($\times$400) \\
\bottomrule
\end{tabularx}
\end{table*}

\begin{enumerate}
    \item \textbf{Shared Frozen Engine Digest:} All six evaluation sets record the identical frozen engine SHA-256 digest: \texttt{6fe5dc92\allowbreak{}554adaad\allowbreak{}94128f44\allowbreak{}d566c826\allowbreak{}a95f0ded\allowbreak{}c332d929\allowbreak{}e6d3e09f\allowbreak{}3ab6baba}. The later repository freeze tag \texttt{freeze-261124benchmark} points to commit \texttt{7fdd7416}, while per-benchmark execution harness revisions and literal Reader IDs are documented verbatim in Table~\ref{tab:protocol_config}. (Note: LongMemEval logs record the literal vendor ID \texttt{deepseek-v4-1-flash-261017}, whereas the other four benchmarks record \texttt{deepseek-v4.1-flash-1017}; provider-side alias equivalence is not separately proven in the lock files.) Across all 10,957 evaluations, 9,286 items were scored by \texttt{gpt-4o-2024-08-06} and 1,671 MemoryAgentBench items used deterministic official metrics.
    \item \textbf{Anti-Leakage Guardrails:} Ingestion, indexing, retrieval, and selection paths are engineered to exclude oracle fields (\texttt{answer}, \texttt{expected\_answer}, \texttt{has\_answer}, \texttt{answer\_session\_ids}, \texttt{judge\_verdict}) and to keep internal event IDs corpus-neutral. On PersonaMem-v2 128k, project preflight and run receipts record stripping all 200 \texttt{role=system} persona profile headers prior to ingestion in accordance with the RAG evaluation protocol~\cite{personamemv2_2025}.
    \item \textbf{Offline Verifiability of Published Judgments:} All 10,957 sanitized predictions, item-level judge scores, and manifests are published~\cite{wang2026longmemos_audit} with an offline verifier (\texttt{python -I verify\_public\_kit.py}; manifest \texttt{SHA256SUMS.txt} digest \texttt{faa2b703...}). We explicitly distinguish offline verification of published judgments and aggregate scores from independent replay of unpublished raw prompt transcripts.
    \item \textbf{Operational Hygiene Disclosures:} Three provenance facts are reported transparently: (i) 719 of 10,957 published prediction lines (6.56\%, 1,347 localized lexical spans) carry conservative \texttt{[redacted]} masks applied to free-text answers. Across the three runs cross-checked against private cold-archive records (BEAM, PersonaMem-v2, MemoryAgentBench; 7,971 items), \texttt{item\_id}, primary scores, and verdicts matched identically, and text changes coincided with the masked rows; during public export, the 1,671 deterministic MemoryAgentBench items (stored as raw JSON \texttt{null} under \texttt{eval\_kind=deterministic}) were normalized to \texttt{judge\_model="deterministic"}; (ii) across the PersonaMem-v2 and MemoryAgentBench cold ledgers, 59,197 sequential records (43,969 + 15,228) verified against all 177,591 per-row request and response SHA-256 digests (per-line digests with contiguous sequence numbers; no cross-row hash chain). Three attempts ended with no recorded response bytes (1 in PersonaMem-v2, 2 in MemoryAgentBench); each authorized retry returned HTTP 200; (iii) recorded token usage across all 5,600 successful Stage-J calls (4,502,455 input and 1,635,387 output tokens) corresponds to USD\,27.61 at the run's accounting rates (USD\,2.50 / USD\,10.00 per 1M tokens). For third-party blind testing, reviewers may request a 72-hour evaluation credential via \texttt{eval@longmemos.com}; the protocol version and engine digest of the allocated endpoint are confirmed in the issuance receipt.
\end{enumerate}

\section{Main Results Across Five Benchmarks}
\label{sec:results}

Table~\ref{tab:main_results} summarizes LongMemOS's recomputed system-level results across all six evaluation sets totaling \textbf{10,957 dataset--item evaluations}. For contextual orientation, Table~\ref{tab:external_refs} lists published system-level reference results from original papers under their own readers, metrics, and aggregation conventions; we did not rerun external systems under a shared protocol and do not assert controlled head-to-head dominance across mismatched protocols.

\begin{table*}[t]
\centering
\caption{Recomputed system-level results of LongMemOS across six evaluation sets (10,957 dataset--item evaluations; LongMemEval-S and M reuse the same 500 item IDs). Per-benchmark execution commits, Reader IDs, and judges are listed in Table~\ref{tab:protocol_config}.}
\label{tab:main_results}
\small
\begin{tabularx}{\textwidth}{@{}l r X@{}}
\toprule
\textbf{Evaluation Set} & \textbf{Records} & \textbf{Recomputed Results (Verified Offline from Published Kit)} \\
\midrule
LongMemEval-S~\cite{wu2024longmemeval} & 500 & 477/500 (\textbf{95.40\%} accuracy) \\
LongMemEval-M~\cite{wu2024longmemeval} & 500 & 462/500 (\textbf{92.40\%} accuracy) \\
LoCoMo (Full)~\cite{maharana2024locomo} & 1,986 & Overall 1,720/1,986 (86.61\%); Cat 1--4: 1,430/1,540 (\textbf{92.86\%}); Cat 5: 290/446 (65.02\%) \\
BEAM (1M \& 10M subsets)~\cite{tavakoli2025beam} & 900 & 45 conversations: 641/900 (\textbf{71.22\%} pass; mean rubric 65.24\%); 1M (700): 73.86\% pass / 67.56\% mean; 10M (200): 62.00\% pass / 57.13\% mean \\
PersonaMem-v2 128k~\cite{personamemv2_2025} & 5,000 & Open-ended mean \textbf{75.92\%}; pass ($\ge 0.5$) 4,018/5,000 (\textbf{80.36\%}); high-scoring ($\ge 0.9$) 3,271/5,000 (\textbf{65.42\%}) \\
MemoryAgentBench (Full)~\cite{hu2025memoryagentbench} & 2,071 & Micro-avg \textbf{75.9210\%}; pass 1,579/2,071 (76.24\%); CR-SH 91/100 (\textbf{91.00\%}); CR-MH 10/100 (10.00\%); full aggregations in Table~\ref{tab:mab_agg} \\
\midrule
\textbf{Total Audited} & \textbf{10,957} & All 10,957 published judgments and aggregate scores verified offline~\cite{wang2026longmemos_audit} \\
\bottomrule
\end{tabularx}
\end{table*}

\begin{table*}[t]
\centering
\caption{Published system-level reference results from original papers (different readers, prompts, and aggregation conventions; not rerun under a shared protocol).}
\label{tab:external_refs}
\small
\begin{tabularx}{\textwidth}{@{}l l l X@{}}
\toprule
\textbf{Benchmark} & \textbf{Reference System} & \textbf{Source} & \textbf{Reported Original Metric, Protocol \& Scope} \\
\midrule
LongMemEval-S & GPT-4o Full-Context & \cite{wu2024longmemeval} (Fig.\,3b) & 60.6\% without Chain-of-Note; 64.0\% with Chain-of-Note \\
LongMemEval-S & Zep (GPT-4o) & \cite{rasmussen2025zep} & 71.2\% (vs.\ 60.2\% GPT-4o baseline in same study) \\
LongMemEval (500k) & DS-V4 / FM-DS-V4 & \cite{flashmemory2026} (Table 1) & 39.3\% (DS-V4) and 40.2\% (FM-DS-V4) at 500k context \\
PersonaMem-v2 128k & PreCoMem (GPT-4.1) & \cite{precomem2026} (Fig.\,3e/f) & 67.84\% open-ended score at 128k context \\
PersonaMem-v2 & GPT-5-Chat & \cite{personamemv2_2025} & 46.2\% open-ended (45.6\% MCQ in original study) \\
MemoryAgentBench & GPT-5-mini Full-Ctx & \cite{hu2025memoryagentbench} (v4, Table 3) & 60.6\% overall; 28.0\% FC-MH (Hu et al.\ v2/v3 max FC-MH: 7.0\%) \\
MemoryAgentBench & GPT-4o / Mem0 & \cite{hu2025memoryagentbench} (v4) & CR-SH: 60.0\% (GPT-4o Full-Ctx), 18.0\% (Mem0; 25.0\% in~\cite{ji2026infini}) \\
MemoryAgentBench & Infini Memory-A & \cite{ji2026infini} (Table 1) & 64.7\% overall (GPT-5-mini, up to 7 turns, R@5); FC-SH 81.0\%; FC-MH 35.0\% \\
MemoryAgentBench & Raw-RAG / MemMachine & \cite{rawrag2026} (Table 4) & 53.41\% (Raw-RAG) and 42.05\% (MemMachine) on 2,071 items (DeepSeek-V4-Flash) \\
\bottomrule
\end{tabularx}
\end{table*}

\subsection{LongMemEval-S and LongMemEval-M: Accuracy by History Length}
\label{sec:lme}
Across LongMemEval~\cite{wu2024longmemeval}, LongMemOS achieves \textbf{95.40\%} (477/500) on LongMemEval-S (approximate scale $\sim$115k tokens per instance) and \textbf{92.40\%} (462/500) on LongMemEval-M (approximate scale $\sim$1.5M tokens per instance)---a \textbf{3.00 percentage-point} decrease across an approximately 13$\times$ increase in history length on the same 500 item IDs. Because benchmark evaluations vary substantially with context truncation, prompting (e.g., Chain-of-Note), and reader choice~\cite{wu2024longmemeval,flashmemory2026}, our 92.40\% result is reported strictly on the full canonical 500-question LongMemEval-M corpus without oracle session injection.

\subsection{PersonaMem-v2 128k: Score Distribution and Slice Analysis}
\label{sec:pmv2}
\begin{figure}[t]
    \centering
    \includegraphics[width=\columnwidth]{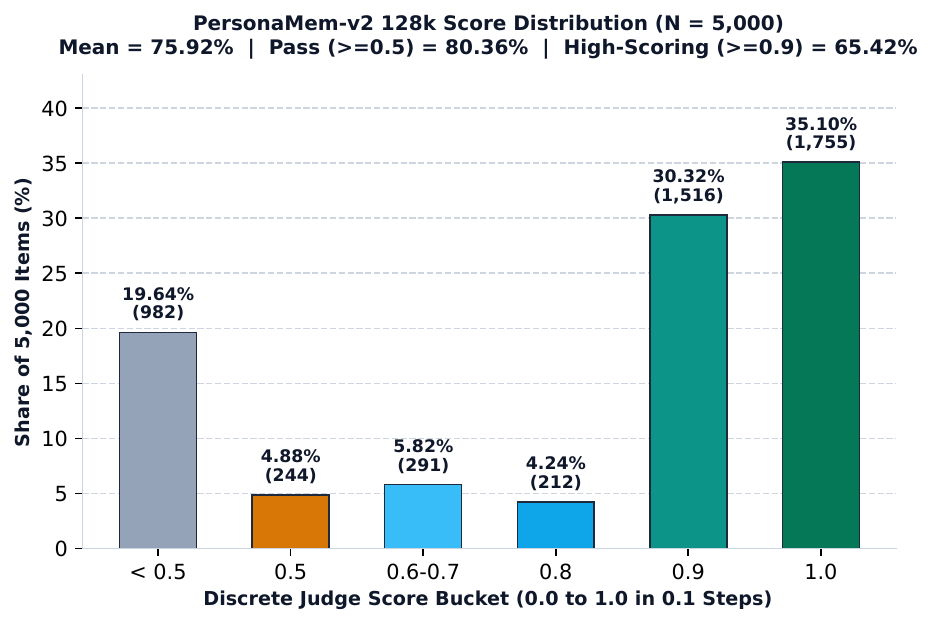}
    \caption{Verified distribution of 11 discrete judge score levels on PersonaMem-v2 128k ($N=5,000$). High-scoring items (judge score $\ge 0.9$) represent 65.42\% of all evaluations, whereas borderline 0.5 items represent 4.88\%.}
    \label{fig:pmv2}
\end{figure}

On PersonaMem-v2 128k~\cite{personamemv2_2025} (5,000 open-ended questions), LongMemOS achieves a mean score of \textbf{75.92\%} (3,796.0/5,000) and a pass rate ($\ge 0.5$) of \textbf{80.36\%} (4,018/5,000). Because the official open-ended rubric assigns 11 discrete score levels ($0.0, 0.1, \dots, 1.0$), Figure~\ref{fig:pmv2} displays the verified six-bucket distribution across all 5,000 items. Only \textbf{4.88\%} (244/5,000) of items receive the borderline score of 0.5, whereas \textbf{65.42\%} (3,271/5,000) achieve high scores $\ge 0.9$ (35.10\% at 1.0 and 30.32\% at 0.9), and \textbf{69.66\%} (3,483/5,000) score $\ge 0.8$.

\begin{figure*}[t]
    \centering
    \includegraphics[width=0.98\textwidth]{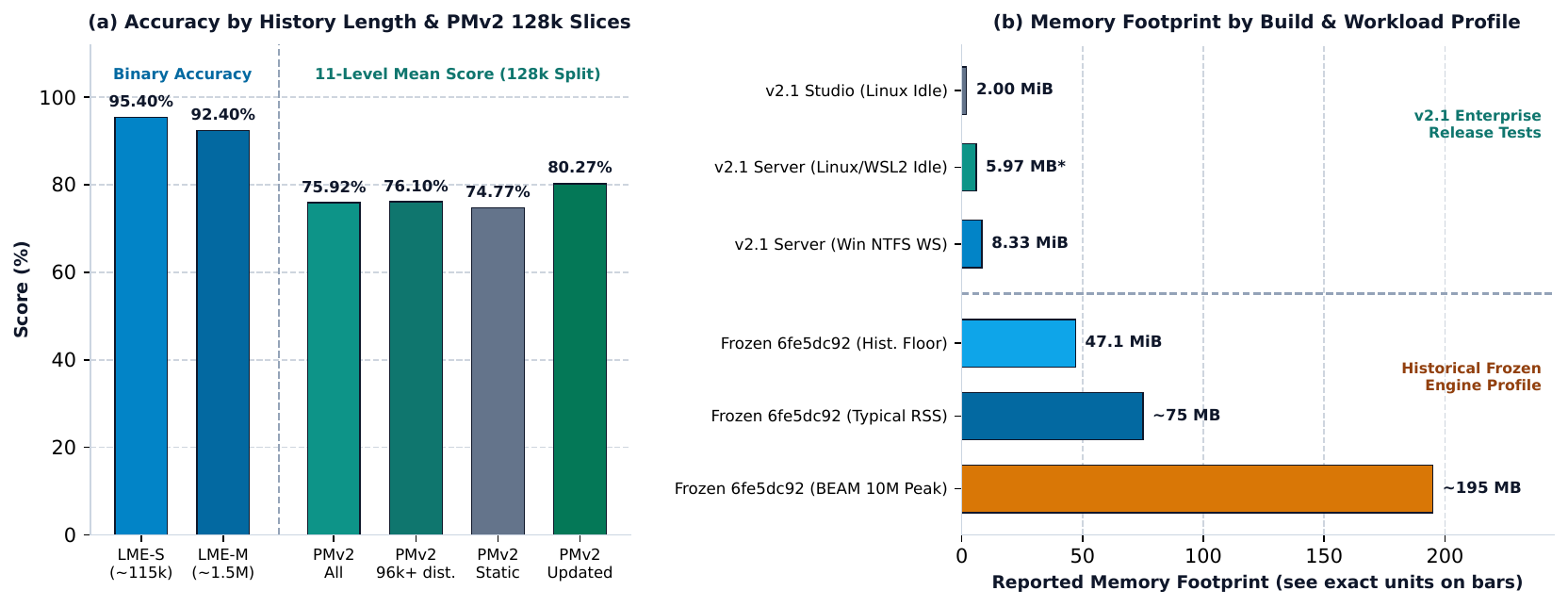}
    \caption{(a) LongMemEval binary accuracy by history length alongside PersonaMem-v2 128k 11-level mean scores across evidence-distance and update slices. (b) Reported memory footprints grouped by build and workload profile (exact units annotated on bars; *Linux/WSL2 server 5.97\,MB uses receipt \texttt{proc\_vmrss\_mb} units).}
    \label{fig:robust}
\end{figure*}

Within the 128k split, Figure~\ref{fig:robust}(a) contrasts key question slices. Across the four \texttt{category.distance} evidence-distance bins, mean scores are 75.70\% ($0\text{--}32\text{k}$, $n=1,047$), 75.23\% ($32\text{--}64\text{k}$, $n=1,521$), 76.63\% ($64\text{--}96\text{k}$, $n=1,589$), and \textbf{76.10\%} ($96\text{k}+$, $n=843$), showing no monotonic drop at the longest evidence distances. Between preference-update groups, updated items (\texttt{updated=True}) average \textbf{80.27\%} ($n=1,047$) versus \textbf{74.77\%} ($n=3,953$) for static items (\texttt{updated=False}), a difference of \textbf{+5.50\,pp} across distinct question subsets. Two relatively weaker slices are \texttt{neutral\_preferences} (68.22\%, $n=858$) and \texttt{knowledge\_query} (68.40\%, $n=824$).

\subsection{MemoryAgentBench (2,071 Items): All Aggregation Conventions}
\label{sec:mab}
\begin{figure*}[t]
    \centering
    \includegraphics[width=0.96\textwidth]{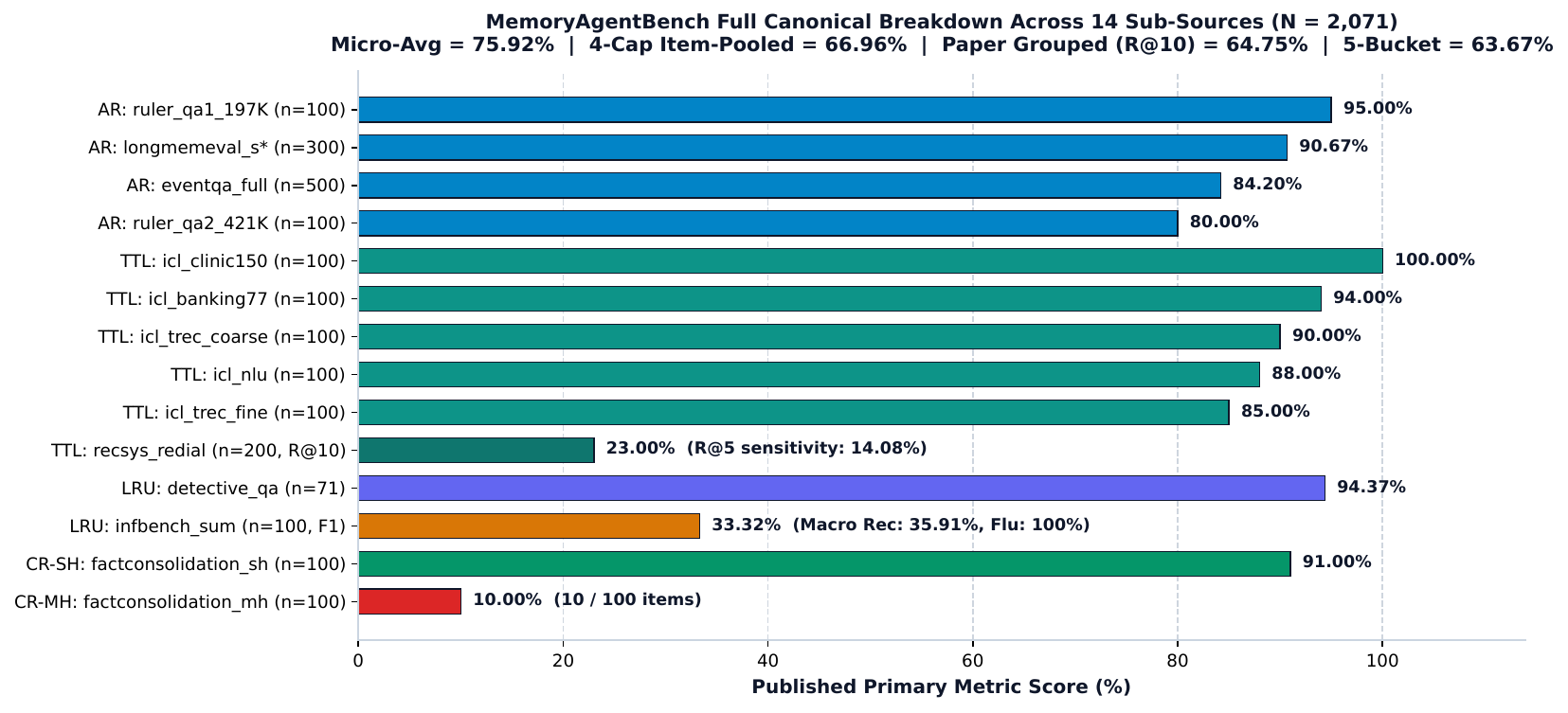}
    \caption{Per-source primary metric scores across all 14 canonical MemoryAgentBench sub-sources ($N=2,071$). \texttt{recsys\_redial} is plotted at its primary R@10 score (23.00\%) with its R@5 cutoff sensitivity (14.08\%) annotated.}
    \label{fig:mab}
\end{figure*}

MemoryAgentBench~\cite{hu2025memoryagentbench} spans 14 sub-sources across four competency areas: Accurate Retrieval (AR, $n=1,000$), Test-Time Learning (TTL, $n=700$), Long-Range Understanding (LRU, $n=171$), and Conflict Resolution (CR-SH $n=100$, CR-MH $n=100$). Because studies aggregate these 14 sub-sources differently, Table~\ref{tab:mab_agg} reports all five matrix aggregations plus the Recall@5 cutoff sensitivity, and Figure~\ref{fig:mab} displays all 14 sub-sources using published primary metrics (\texttt{recsys\_redial} at R@10 = 23.00\%, with R@5 = 14.08\% noted alongside). For reference, an unweighted arithmetic mean across all 14 sub-sources directly yields 75.6112\%.

\begin{table}[t]
\centering
\caption{Full-suite MemoryAgentBench ($N=2,071$) across all five matrix aggregation formulas and the R@5 cutoff sensitivity.}
\label{tab:mab_agg}
\small
\begin{tabularx}{\columnwidth}{@{}X r@{}}
\toprule
\textbf{Aggregation Formula ($N=2,071$)} & \textbf{Score} \\
\midrule
Micro-average across all 2,071 items & \textbf{75.9210\%} \\
Equal capabilities; equal sources within each cap & 70.4529\% \\
Equal capabilities; item-pooled within each cap & 66.9565\% \\
Paper subtask-grouped (ReDial@10) & 64.7529\% \\
Five pooled buckets (CR-SH \& CR-MH separate) & 63.6652\% \\
\midrule
\textit{Cutoff sensitivity:} Paper grouped w/ ReDial@5 & 63.6383\% \\
\bottomrule
\end{tabularx}
\end{table}

Three observations merit explicit note:
\begin{itemize}
    \item \textbf{Single-hop conflict resolution (CR-SH):} LongMemOS scores \textbf{91.00\%} SubEM (91/100; 90.00\% EM, 90.33\% token F1) on \texttt{factconsolidation\_sh\_262k}. Published system-level references on this split include 60.0\% for GPT-4o full-context and 18.0\% for Mem0 in Hu et al.~\cite{hu2025memoryagentbench} (25.0\% for Mem0 and 81.0\% for Infini Memory-A in Ji et al.~\cite{ji2026infini}).
    \item \textbf{Multi-hop conflict resolution (CR-MH):} LongMemOS scores \textbf{10.00\%} SubEM (10/100; 10.00\% EM, 11.45\% token F1). For historical context, the highest reported score in Hu et al.\ v2/v3 (22 evaluated rows) was 7.0\%; later system-level reports include 28.0\% for GPT-5-mini in Hu et al.\ v4 (Table 3)~\cite{hu2025memoryagentbench} and 35.0\% for Infini Memory-A in Ji et al.\ (Table 1)~\cite{ji2026infini}. Multi-hop conflict resolution remains a clear limitation of our frozen binary (Section~\ref{sec:limitations}).
    \item \textbf{Recall@5 cutoff sensitivity:} Recomputing \texttt{recsys\_redial\_full} strictly at R@5 (14.0833\% vs.\ 23.00\% at R@10) yields \textbf{63.6383\%} under the paper subtask grouping. This sits 1.06\,pp below the published 64.7\% score of 7-turn agentic Infini Memory-A~\cite{ji2026infini} while remaining above published full-context GPT-5-mini (60.6\%~\cite{hu2025memoryagentbench}), Raw-RAG (53.41\%~\cite{rawrag2026}), and MemMachine (42.05\%~\cite{rawrag2026}) references (under each paper's own reader and scoring stack).
\end{itemize}

\subsection{LoCoMo and BEAM (1M and 10M Subsets)}
\label{sec:locomo_beam}
On LoCoMo~\cite{maharana2024locomo} (1,986 items total), LongMemOS scores \textbf{86.61\%} overall (1,720/1,986), breaking down into \textbf{92.86\%} across Categories 1--4 (1,430/1,540: Cat 1 90.43\%, Cat 2 93.15\%, Cat 3 75.00\%, Cat 4 95.60\%) and \textbf{65.02\%} on Category 5 adversarial questions (290/446). On the official BEAM~\cite{tavakoli2025beam} 1M and 10M subsets evaluated here (45 conversations, 900 questions out of the 100-conversation / 2,000-question full benchmark), LongMemOS achieves \textbf{71.22\%} overall pass rate (641/900; mean rubric score 65.24\%), comprising \textbf{73.86\%} pass rate (67.56\% mean) on BEAM-1M ($n=700$) and \textbf{62.00\%} pass rate (\textbf{57.13\%} rubric mean) on BEAM-10M ($n=200$). Across the 10 conversations in the BEAM-10M split, median local ingestion time was 301.35\,s (range 186.07--344.43\,s, 0 ingestion retries; peak \texttt{tmpfs} storage footprint 222.4\,MB, distinct from the $\sim$195\,MB process RSS reported in historical profiling).

\section{System Efficiency and Reader Sensitivity}
\label{sec:efficiency}

\subsection{Physical Footprint Separated by Build and Workload}
\label{sec:physical}
Table~\ref{tab:physical} separates physical measurements across three distinct software objects: (i) historical measurements published for the frozen benchmark engine \texttt{6fe5dc92}, (ii) separate compiled \texttt{--release} tests of the v2.1 enterprise server on Linux/WSL2 and native Windows NTFS, and (iii) the standalone \texttt{lmos-studio} management binary. All tested write paths execute zero embedded ML models and zero write-time LLM calls (USD\,0 in write-time model charges; host compute, storage, Reader, and Judge costs are accounted separately).

\begin{table*}[t]
\centering
\caption{Physical efficiency measurements strictly separated by software build, operating system, process state, and unit convention.}
\label{tab:physical}
\small
\begin{tabularx}{\textwidth}{@{}l X l@{}}
\toprule
\textbf{Build / Process} & \textbf{Environment, Workload \& Sampling Scope} & \textbf{Measured Value (Exact Units)} \\
\midrule
Frozen \texttt{6fe5dc92} (Hist.) & Historical benchmark profile: cold start / observed floor / typical resident / BEAM-10M peak & 167\,ms; 47.1\,MiB floor; $\sim$75\,MB typical; $\sim$195\,MB peak \\
\midrule
v2.1 \texttt{mb-server} (Linux) & Linux/WSL2 native \texttt{/tmp}: cold start median of 3 runs (51.7, 40.3, 39.7\,ms) & 40.3\,ms median \\
v2.1 \texttt{mb-server} (Linux) & Linux/WSL2 idle process (\texttt{/proc} \texttt{VmRSS}, receipt units; admin endpoint 6.1\,MB) & 5.97\,MB (receipt units) \\
v2.1 \texttt{mb-server} (Linux) & Linux/WSL2 100-query recall P95 (server / client end-to-end) & 4.80\,ms / 5.31\,ms \\
v2.1 \texttt{mb-server} (Win) & Native Windows NTFS: cold start median of 3 runs (53.7, 59.3, 59.8\,ms) & 59.3\,ms median \\
v2.1 \texttt{mb-server} (Win) & Native Windows NTFS idle memory (working set / private bytes, $2^{20}$ conversion) & 8.33\,MiB / 2.09\,MiB \\
v2.1 \texttt{mb-server} (Win) & Native Windows NTFS 100 trilingual queries P95 (server / client end-to-end) & 7.06\,ms / 32.20\,ms \\
\midrule
v2.1 \texttt{lmos-studio} & Standalone Linux binary with embedded SPA (executable size / idle RSS) & 1,065,632\,B (1.02\,MiB) / 2.00\,MiB \\
Write-Path Model Fee & Write-time LLM / embedding API charges per ingest & USD\,0.00 (0 write-time model calls) \\
\bottomrule
\end{tabularx}
\end{table*}

\subsection{Reader Sensitivity on 225 Paired Items (AB-225)}
\label{sec:ab225}
To inspect downstream reader sensitivity while holding frozen retrieval outputs strictly fixed, we conducted a paired pre-run comparison (\texttt{LM-R46-AB225}, 225 items verified byte-identical in Stage-S prompt SHA-256 across both arms) between \texttt{deepseek-v4.1-flash-1017} and \texttt{gemini-4-carbon} (Flex service tier; recorded output caps adjusted from 16,384 to 32,768 across completed batches of 122, 49, and 54 items). Table~\ref{tab:ab225} reports all sampled strata without omission.

\begin{table}[t]
\centering
\caption{Paired reader sensitivity on 225 items (\texttt{LM-R46-AB225}) with identical Stage-S retrieval prompts (Flash minus Gemini Flex).}
\label{tab:ab225}
\small
\begin{tabularx}{\columnwidth}{@{}X r r r r@{}}
\toprule
\textbf{Stratum} & \textbf{$n$} & \textbf{Flash} & \textbf{Gemini} & \textbf{$\Delta$ (pp)} \\
\midrule
All paired items & 225 & 69.18\% & 69.46\% & $-0.28$ \\
\midrule
PersonaMem-v2 (all) & 100 & 77.80\% & 76.40\% & $+1.40$ \\
\quad PMv2 32k & 50 & 79.40\% & 81.00\% & $-1.60$ \\
\quad PMv2 128k & 50 & 76.20\% & 71.80\% & $+4.40$ \\
\midrule
MAB (5 strata) & 125 & 62.28\% & 63.91\% & $-1.63$ \\
\quad AR & 25 & 76.00\% & 76.00\% & $0.00$ \\
\quad TTL & 25 & 74.00\% & 74.00\% & $0.00$ \\
\quad \textbf{LRU} & 25 & \textbf{57.38\%} & \textbf{65.54\%} & \textbf{$-8.16$} \\
\quad CR-SH & 25 & 96.00\% & 96.00\% & $0.00$ \\
\quad CR-MH & 25 & 8.00\% & 8.00\% & $0.00$ \\
\bottomrule
\end{tabularx}
\end{table}

With identical retrieval inputs, the two readers tied in mean score across four 25-item MemoryAgentBench strata (AR, TTL, CR-SH, CR-MH; 6 individual AR items differed while averaging identically). On the fifth stratum, \textbf{LRU} (long-range understanding/summarization), Gemini Flex outperformed Flash by \textbf{+8.16\,pp} (65.54\% vs.\ 57.38\%), demonstrating that generation quality remains influential on synthesis-heavy tasks and precluding any general claim of reader independence. Conversely, on the 100 PersonaMem-v2 items, Flash averaged 77.80\% versus 76.40\% (+1.40\,pp; 76.20\% vs.\ 71.80\% on the 50-item 128k subset). Across all 225 items, Stage-A latency ratios (Gemini Flex divided by Flash, nearest-rank P95) were \textbf{3.70$\times$} at the median (47.20\,s vs.\ 12.76\,s) and \textbf{10.32$\times$} at P95 (379.29\,s vs.\ 36.76\,s); restricted to the 100 PersonaMem-v2 items, the ratios were 3.08$\times$ median and 7.31$\times$ P95. These measurements are descriptive for the sampled items and recorded service tiers; full per-item public release of multi-reader ablations remains future work.

\section{Diagnostic Failure Analysis and Limitations}
\label{sec:limitations}

To guide subsequent engineering without conflating observational signals with proven root causes, we audited \textbf{1,638 unique failure/partial-loss items} spanning three benchmark families and six targeted slices (MAB 352, PersonaMem-v2 1,130, LoCoMo Cat 5 156). In our forensic archive, exclusive five-way causal counts remain unresolved (\texttt{null}) because definitive attribution requires paired Reader counterfactuals and hop-level annotations. Three diagnostic slices highlight key empirical boundaries:

\begin{enumerate}
    \item \textbf{LoCoMo Cat 5 Adversarial Items (65.02\%, 290/446; 156 failed):} Across the 156 failed items, the historical Reader dossier already contained all annotated gold turns for \textbf{155 items}, with zero reader token-budget truncations. Yet \textbf{69 of 156} incorrect answers contained the adversarial distractor string (0 exact matches to the distractor; 0 matches to narrow explicit English abstention phrases). While this indicates that missing annotated turns were rarely the bottleneck, separating abstention gating from Reader generation behavior requires paired counterfactual tests.
    \item \textbf{MAB \texttt{infbench\_sum} Long-Document Summarization (F1 33.32\%, $n=100$):} Generated summaries achieved 100.00\% on the rubric fluency sub-metric, while macro key-point recall was \textbf{35.91\%}. Pooling all annotated key points across the 100 summaries, \textbf{935 of 2,594} points were recovered (\textbf{36.04\%}) and \textbf{1,659} were missed.
    \item \textbf{MAB \texttt{CR-MH} Multi-Hop Conflict Resolution (10.00\%, 90/100 failed):} Among the 90 failed items, \textbf{30 dossiers} contained a qualifying literal reference-answer match ($\ge 4$ characters) and \textbf{60 dossiers} did not. Hop-level availability (first-hop bridge vs.\ second-hop updated evidence) and the respective causal contributions of retrieval, synthesis, and version propagation remain unmeasured.
\end{enumerate}

\paragraph{Paired Recall-Depth Coverage Replay ($K=20 \to 50 \to 100$).}
Independently of the historical Reader pipeline, we replayed all 156 failed LoCoMo Cat 5 questions (160 annotated gold turns) directly against frozen binary \texttt{6fe5dc92} on isolated per-dialogue databases at $K \in \{20, 50, 100\}$. This replay measured turn-level coverage only (latency and downstream Reader score deltas were not recorded in this replay). Annotated turn coverage increased monotonically from \textbf{76.250\%} (122/160 at $K=20$) to \textbf{83.125\%} (133/160 at $K=50$) and \textbf{88.125\%} (141/160 at $K=100$), recovering \textbf{+19 gold turns} (+11.875\,pp, 19 questions improved, 0 lost). Guided by these diagnostics, our ongoing v2.1 research investigates four engineering hypotheses---multi-factor abstention gating, cross-chunk neighborhood cohesion, bounded zero-LLM two-hop traversal, and deep-$K$ fusion---subject to strict non-regression gates.

\section{Prior Memory Systems and Evaluation Benchmarks}
\label{sec:related}

\paragraph{Write-Time LLM Extraction and Temporal Graph Frameworks.}
Mem0~\cite{chhikara2025mem0} and Zep/Graphiti~\cite{rasmussen2025zep} use LLM pipelines to extract facts and update temporal memory structures. LongMemOS explores an orthogonal systems point: eliminating write-time model calls completely, preserving verbatim encrypted records with UTF-8 byte anchors, and shifting conflict state resolution to deterministic indexing, explicit \texttt{supersedes} chains, and optional off-path consolidation.

\paragraph{Agentic Multi-Turn Retrieval and Sparse Long-Context Methods.}
Infini Memory~\cite{ji2026infini} maintains structured topic documents and executes multi-turn agentic search loops (up to 7 turns with GPT-5-mini), reporting 64.7\% overall and 35.0\% FC-MH on MemoryAgentBench. PreCoMem~\cite{precomem2026} explores predictive cognitive memory for 128k dialogue agents, while FlashMemory~\cite{flashmemory2026} targets sparse attention indexing for ultra-long contexts, and Raw-RAG~\cite{rawrag2026} demonstrates strong baseline performance for simple retrieval over 2,071 MemoryAgentBench items. LongMemOS focuses on single-pass local deterministic retrieval, zero write-time model charges, and verifiable enterprise storage isolation.

\paragraph{Long-Horizon Evaluation Benchmarks.}
Recent benchmarks---LongMemEval~\cite{wu2024longmemeval}, PersonaMem-v2~\cite{personamemv2_2025}, MemoryAgentBench~\cite{hu2025memoryagentbench}, LoCoMo~\cite{maharana2024locomo}, and BEAM~\cite{tavakoli2025beam}---probe complementary dimensions including history scaling, implicit preferences, incremental conflict updates, adversarial abstention, and multi-million-token endurance. Publishing complete per-item judgments across all five benchmark families under a single engine digest facilitates transparent, reproducible systems comparisons.

\section{Conclusion}
\label{sec:conclusion}

We introduced \textbf{LongMemOS}, a single-executable deterministic memory operating system built around a zero-LLM, zero-learned-embedding write path, encrypted immutable UTF-8 storage, and the open Unified Agent Memory Protocol (UAMP v0.2.0)~\cite{wang2026uamp}. Evaluated across 10,957 dataset--item evaluations spanning five public benchmark families using a single frozen engine digest (\texttt{6fe5dc92}), LongMemOS achieves 95.40\% on LongMemEval-S, 92.40\% on LongMemEval-M, 92.86\% on LoCoMo Cat 1--4 (65.02\% Cat 5), 71.22\% pass rate on BEAM 1M/10M subsets, 75.92\% mean (80.36\% pass, 65.42\% $\ge 0.9$) on PersonaMem-v2 128k, and 75.92\% micro-average (91.00\% CR-SH, 10.00\% CR-MH, 63.64\% R@5 sensitivity) on MemoryAgentBench. Historical frozen-engine measurements report $\sim$75\,MB typical resident memory and $\sim$195\,MB peak on BEAM-10M with USD\,0 in write-time model charges, while separate v2.1 enterprise release builds cold-start in 40.3\,ms (Linux/WSL2) and 59.3\,ms (Windows NTFS). By releasing our 10,957-record sanitized judgment kit~\cite{wang2026longmemos_audit}, UAMP v0.2.0 specification, and transparent diagnostic failure analysis, we aim to support rigorous, reproducible engineering for enterprise agent memory.

\bibliographystyle{plainnat}
\bibliography{references}

\end{document}